\documentclass[11pt,letterpaper]{article}
\usepackage[T1]{fontenc}
\usepackage[margin=1in,left=1.08in,right=1.08in]{geometry}
\usepackage{amsmath,amsthm}
\usepackage{lmodern,amssymb}
\usepackage{microtype}
\usepackage[numbers,sort&compress]{natbib}
\usepackage{xcolor}
\definecolor{DarkBlue}{HTML}{00008B}
\usepackage[colorlinks=true,allcolors=DarkBlue,bookmarksnumbered=true]{hyperref}
\hypersetup{
  pdftitle={Uniform Convergence and Optimal Agnostic Learning under Dobrushin Dependence},
  pdfauthor={Zhengbin Chen, Yunsen Liang, Xinyu Wang},
  pdfkeywords={VC dimension, uniform convergence, Dobrushin uniqueness, agnostic PAC learning, dependent data}}
\newcommand{\doi}[1]{\href{https://doi.org/#1}{\nolinkurl{doi:#1}}}
\newtheorem{theorem}{Theorem}[section]
\newtheorem{lemma}[theorem]{Lemma}
\newtheorem{proposition}[theorem]{Proposition}
\newtheorem{corollary}[theorem]{Corollary}
\theoremstyle{definition}
\newtheorem{definition}[theorem]{Definition}
\theoremstyle{plain}
\newcommand{\X}{\mathcal X}
\newcommand{\Z}{\mathcal Z}
\newcommand{\HH}{\mathcal H}
\newcommand{\F}{\mathcal F}

\newcommand{\E}{\mathbb E}
\newcommand{\ind}{\mathbf 1}
\newcommand{\TV}{\mathrm{TV}}
\DeclareMathOperator{\Var}{Var}

\newcommand{\email}[1]{\href{mailto:#1}{\textcolor{black}{\texttt{#1}}}}
\title{\vspace{-1.1em}\bfseries Uniform Convergence and Optimal Agnostic Learning\\ under Dobrushin Dependence}
\author{Zhengbin Chen\thanks{Shanghai University of Finance and Economics. \email{zbchen2005@gmail.com}}
\and Yunsen Liang\thanks{Gaoling School of Artificial Intelligence, Renmin University of China. \email{miraclysyunsenl@gmail.com}}
\and Xinyu Wang\thanks{Shenzhen International Graduate School, Tsinghua University. \email{xy-w26@mails.tsinghua.edu.cn}}}
\date{}
\begin{document}
\maketitle
\vspace{-1.4em}
\begin{abstract}
We study binary classification from $m$ observations with a common marginal and Dobrushin coefficient at most $a<1$. For every class of VC dimension $d\ge1$ admitting measurable empirical risk minimization, uniform convergence and agnostic PAC learning both require $\Theta((d+\tau)/((1-a)\varepsilon^2))$ samples for small error $\varepsilon$ and failure probability $\delta=e^{-\tau}\le1/4$. As $\varepsilon\to0$ with $d=o(\tau)$, the leading constants are $1/2$ and $2$, respectively, uniformly in $a$. The learning lower bound holds even for randomized improper learners and exchangeable samples. For $d\le N=m(1-a)$ we bound the error in estimating risk differences simultaneously over all disagreement scales $r\in[0,1]$. For each $m$ and $a$, a single exchangeable law attains the matching lower bound at each scale $r$ on the subclass of risk at most $r/2$ in a fixed VC class. Below $U=(d\log(eN/d)+\tau)/N$, the rate is $d/m+U/(1+\log(U/\max\{aU,r\}))$, capped at one. It is constant for $r\le aU$ and reduces to $d/m$ when $a=r=0$.
\end{abstract}

\section{Introduction}

Suppose we observe one labeled example at each vertex of a network. How well does empirical error estimate risk under the common marginal? Selecting a classifier calls for a uniform bound. Comparing classifiers that usually agree calls for finer control of risk differences.

For independent data, estimating the probabilities of half-lines amounts to estimating a distribution function. In 1956, Dvoretzky, Kiefer, and Wolfowitz~\cite{dkw} bounded the largest estimation error. Massart~\cite{massart} later obtained the sharp tail bound $2e^{-2m\varepsilon^2}$ at error $\varepsilon$.

In 1971, Vapnik and Chervonenkis~\cite{vc} related uniform convergence to the growth of the number of traces on finite samples. For VC dimension $d$, the Sauer--Shelah lemma~\cite{sauer,shelah} bounds this growth by a polynomial of degree $d$. Counting all traces at once costs an extra logarithm. Empirical process theory and VC packing~\cite{dudley,talagrand,haussler} explain how to remove it. Two classifiers that disagree with probability $q$ have a loss difference of variance at most $q$. Summing fluctuations over disagreement scales gives the global rate $\sqrt{d/m}$ for $d\ge1$.

In Valiant's probably approximately correct (PAC) model~\cite{valiant}, Blumer et al.~\cite{blumer} characterized distribution-free learnability by finite VC dimension under standard measurability assumptions. In agnostic learning~\cite{kearns}, uniform error $\varepsilon$ guarantees excess risk at most $2\varepsilon$ for empirical risk minimization. For independent samples, Kontorovich and Pinelis~\cite{kontorovich} derived exact lower bounds on the minimax expected excess risk. Relative deviations give faster rates when near-optimal classifiers largely agree~\cite{ginekoltchinskii,massartnedelec}.

The dependence condition comes from statistical mechanics. In 1968 and 1970, Dobrushin~\cite{dobrushin68,dobrushin70} studied when single-site conditional laws determine a random field. He measured the influence of $j$ on $i$ by the largest change in the conditional law at $i$ when only $j$ changes. If the total influence on each site is below one, single-site updates contract perturbations and yield concentration~\cite{chatterjee,wu}.

In 2019, Dagan, Daskalakis, Dikkala, and Jayanti~\cite{dagan} proved agnostic learnability for finite-VC classes under Dobrushin's condition and asked about uniform convergence~\cite[Section~5]{dagan}. We obtain sharp rates for both tasks and determine how dependence affects each disagreement scale.

\subsection{Our results}\label{sec:contributions}

Let $\X$ be a measurable space and $\Z=\X\times\{0,1\}$. The observations $Z_i=(X_i,Y_i)$ in $S=(Z_1,\ldots,Z_m)$ have common law $D$ on $\Z$. Assume that the Dobrushin coefficient of $S$ is at most $a\in[0,1)$ (Definition~\ref{def:dobrushin}). For $(X,Y)\sim D$, write $Df=\E f(X,Y)$ and $P_mf=m^{-1}\sum_{i=1}^m f(Z_i)$.

Fix a nonempty class $\HH$ of measurable binary classifiers on $\X$ with VC dimension $d<\infty$. For the loss $\ell_h(x,y)=\ind\{h(x)\ne y\}$, write $L_S(h)=P_m\ell_h$ and $L_D(h)=D\ell_h$. Set $\mathcal L_{\HH}=\{\ell_h:h\in\HH\}\cup\{0\}$ and define
\[
 \Delta(S)=\sup_{h\in\HH}|L_S(h)-L_D(h)|,\qquad
 \omega_S(r)=\sup_{\substack{f,g\in\mathcal L_{\HH}\\ D\{f\ne g\}\le r}}
      |(P_m-D)(f-g)| \quad (0\le r\le1).
\]
For $f=\ell_h$ and $g=0$, the disagreement probability is the risk of $h$. Write $b=1-a$, $N=mb$, $v=\max\{d,1\}$ and $\tau=\log(1/\delta)$ for failure probability $\delta$.

\begin{theorem}[Uniform and relative convergence]\label{thm:main}
Assume $\Delta$ is product measurable on the full labeled sample space $\Z^m$. For $0<\delta<1$, on a measurable event of probability at least $1-\delta$,
\begin{equation}\label{eq:main}
 \Delta(S)\le C\sqrt{\frac vN}+\sqrt{\frac{\tau}{2N}} .
\end{equation}
For $N\ge v$ put
\[
 U=\frac{v\log(eN/v)+\tau}{N},\qquad
 L_a(r)=1+\min\{\log(1/a),\log_+(U/r)\}.
\]
On the same event, $\omega_S(r)\le C\Psi_a(r)$ simultaneously for $0\le r\le1$, where
\begin{equation}\label{eq:relative}
 \Psi_a(r)=\min\left\{1,\sqrt{\frac{r[v\log(e/r)+\tau]}{N}}
                   +\frac vm+\frac{U}{L_a(r)}\right\}.
\end{equation}
Here $\log_+x=\max\{0,\log x\}$, with endpoint values by continuity. For $a=0$, $\omega_S(0)\le Cv/m$ almost surely. The constant $C$ is universal.
\end{theorem}

For $r\ge U$ the square root in~\eqref{eq:relative} determines the rate. For $r\le U$ the bound has order $\min\{1,v/m+U/L_a(r)\}$. As $r$ decreases, the logarithmic gain stops at $r=aU$. Under independence at fixed confidence,
\[
 \Psi_0(d/m)\asymp\frac dm\,\frac{\log(m/d)}{\log\log(m/d)}
 \qquad(m/d\to\infty).
\]
For $d=1$ this is the order of the largest fraction of $m$ balls falling in one of $m$ bins under uniform random allocation~\cite{raab}.

Write $\mathcal E_D(h)=L_D(h)-\inf_{g\in\HH}L_D(g)$ for excess risk. Any empirical risk minimizer satisfies $\mathcal E_D(\widehat h)\le2\Delta(S)$. Definition~\ref{def:pac} gives the sample complexities $m_{\HH}^{\mathrm{UC}}$ and $m_{\HH}$ of uniform convergence and agnostic PAC learning.

\newpage
\begin{theorem}[Agnostic PAC learning]\label{thm:pac}
Let $d\ge1$, $0\le a<1$ and $0<\delta\le1/4$. For any $m\ge1$, let $\widehat h$ be the output of any learner, possibly randomized and improper. There is an exchangeable sample law with some marginal $D$ and Dobrushin coefficient at most $a$ such that
\begin{equation}\label{eq:agnostic}
 \Pr\left\{\mathcal E_D(\widehat h)\ge
 c\min\left\{1,\sqrt{\frac{d+\tau}{N}}\right\}\right\}>\delta .
\end{equation}
If $\HH$ admits measurable empirical risk minimization at every sample size, then
\begin{equation}\label{eq:pac}
 m_{\HH}^{\mathrm{UC}}(\varepsilon,\delta;a)\asymp m_{\HH}(\varepsilon,\delta;a)
 \asymp\frac{d+\tau}{(1-a)\varepsilon^2}
 \qquad(0<\varepsilon\le c_0),
\end{equation}
with universal constants. For $0<\varepsilon\le1/2$, writing only the accuracy argument, we have
\begin{equation}\label{eq:squeeze}
 \sqrt{2(1-\varepsilon^2)(\tau-\log 2)}-2
 \le \varepsilon\sqrt{b\,m_{\HH}(\varepsilon)}
 \le \varepsilon\sqrt{b\,m_{\HH}^{\mathrm{UC}}(\varepsilon/2)}
 \le \sqrt{2\tau}+C\sqrt d .
\end{equation}
Consequently, as $\varepsilon\to0$ with $d=o(\tau)$, uniformly over $0\le a<1$,
\begin{equation}\label{eq:constants}
 \frac{(1-a)\varepsilon^2}{\tau}
 \bigl(m_{\HH}^{\mathrm{UC}}(\varepsilon,\delta;a),\,m_{\HH}(\varepsilon,\delta;a)\bigr)
 \longrightarrow \bigl(\tfrac12,\,2\bigr).
\end{equation}
\end{theorem}

In~\eqref{eq:constants}, agnostic learning asymptotically requires four times as many samples as uniform convergence. We next show that~\eqref{eq:relative} is sharp at every scale.

\begin{theorem}[Sharpness at every disagreement scale]\label{thm:local}
Let $X$ be uniform on $[0,1]$ and $Y=0$. For each $d\ge1$ there is a class $\HH_d$ of VC dimension $d$ with the following properties. For $0\le r\le1$, the nested classes
\[
 \HH_{d,r}=\{h\in\HH_d:L_D(h)\le r/2\}
\]
have VC dimension $d$ and satisfy $D\{f\ne g\}\le r$ for all $f,g\in\mathcal L_{\HH_{d,r}}$. For $m\ge2$, $0\le a<1$, $N\ge d$ and $0<\delta\le1/4$, the exchangeable P\'olya sample~\eqref{eq:urn} has row sums $a$ and satisfies, for each $r\in[0,1]$,
\begin{equation}\label{eq:local-lower}
 \Pr\left\{\sup_{h\in\HH_{d,r}}\bigl(L_S(h)-L_D(h)\bigr)\ge c\Psi_a(r)\right\}>\delta .
\end{equation}
Here $c>0$ is universal. In particular, the modulus of $\HH_d$ satisfies $\Pr\{\omega_S(r)\ge c\Psi_a(r)\}>\delta$ at each scale.
\end{theorem}

\begin{corollary}[Fast rates]\label{cor:erm}
On the event of Theorem~\ref{thm:main}, for $N\ge v$, every $h\in\HH$ with $L_S(h)=0$ satisfies $L_D(h)\le CU$. Suppose $h_*$ minimizes $L_D$ in $\HH$ and for some $B>0$ and $0<\beta\le1$,
\[
 D\{h(X)\ne h_*(X)\}\le B\bigl(L_D(h)-L_D(h_*)\bigr)^\beta
 \qquad(h\in\HH).
\]
Then every $\widehat h\in\HH$ with $L_S(\widehat h)\le\inf_{h\in\HH}L_S(h)+\eta$, $\eta\ge0$, satisfies
\[
 L_D(\widehat h)-L_D(h_*)\le C\bigl(\eta+U+(BU)^{1/(2-\beta)}\bigr).
\]
\end{corollary}
\begin{proof}
For $q>0$, $q[v\log(e/q)+\tau]/N=qU+(vq/N)\log(v/(Nq))\le qU+U^2/e$ by $x\log(1/x)\le1/e$. Since $v/m\le U$, this gives $\Psi_a(q)\le\sqrt{qU}+3U$ for all $q\in[0,1]$.

Let $f,g\in\mathcal L_{\HH}$ with $R=D(f-g)\ge0$, $P_m(f-g)\le\eta$ and $D\{f\ne g\}\le BR^\beta$. Then $R\le\eta+C(U+\sqrt{BU}R^{\beta/2})$, so Young's inequality gives $R\le C'(\eta+U+(BU)^{1/(2-\beta)})$. For consistency take $(f,g)=(\ell_h,0)$, $B=\beta=1$ and $\eta=0$. For approximate minimization take $(f,g)=(\ell_{\widehat h},\ell_{h_*})$.
\end{proof}

\subsection{Related Work}\label{sec:related}

\paragraph{Learning from dependent data.}
For stationary sequences, Nobel and Dembo~\cite{nobeldembo} transferred uniform strong laws for independent observations to $\beta$-mixing processes with the same marginal, under suitable measurability conditions. Adams and Nobel~\cite{adams} showed that stationarity and ergodicity suffice for countable VC classes of Borel sets on complete separable metric spaces. Under ergodicity alone, convergence can be arbitrarily slow even for a single set.

Quantitative bounds for mixing processes reflect the cost of separating observations. Yu~\cite{yu} compared separated blocks with independent copies to obtain rates for VC classes. Karandikar and Vidyasagar~\cite{karandikar} treated families of processes with a common mixing bound. In the Rademacher bound of Mohri and Rostamizadeh~\cite[Theorem~1]{mohri}, using alternating blocks of length $\ell$ among $m=2q\ell$ observations gives a complexity term based on $q$ independent draws. The failure probability increases by $2(q-1)\beta(\ell)$, where $\beta(\ell)$ is the mixing coefficient at lag $\ell$. For $\alpha$-mixing processes, Steinwart and Christmann~\cite{steinwart} used localization to derive fast rates for regularized empirical risk minimization.

On a dependency graph, disjoint vertex sets with no edge between them index independent collections of observations. Usunier, Amini, and Gallinari~\cite{usunier} used fractional covers by independent sets for examples that share inputs. The chromatic PAC-Bayes bounds of Ralaivola, Szafranski, and Stempfel~\cite{ralaivola} give an effective sample size of $m/\chi_f$, where $\chi_f$ is the fractional chromatic number of a dependency graph. Ab\'el\`es, Neu, and Clerico~\cite{abelesgraph} allow the influence of distant observations on expected losses to decay with graph distance.

\paragraph{Learning under Dobrushin's condition.}
A dependency graph can be complete even when every individual influence is small. In the urn model of Section~\ref{sec:sharp}, all pairs of observations are dependent for $a>0$ and nondegenerate $D$, yet each site has total incoming influence $a$. Dagan et al.~\cite[Section~7, full version]{dagan} give a related example in which weak long-range interactions force long blocks in a mixing bound.

Under the total variation condition, Dagan et al.~\cite[Theorem~4.5 and Corollary~4.6]{dagan} proved agnostic learnability for finite-VC classes. Their compression argument controls a predictor reconstructed from a small part of the sample. When the log-influence coefficient is at most a fixed $c<1/2$, their Gaussian complexity bound under the joint sample law gives the independent-sample VC rate~\cite[Theorem~5.3 and Eq.~(18)]{dagan}. The log-influence coefficient can be arbitrarily large at fixed total variation influence, even for two sites (Section~\ref{sec:preliminaries}). Theorems~\ref{thm:main} and~\ref{thm:pac} give sharp rates under the total variation condition alone.

\section{Preliminaries}\label{sec:preliminaries}

Write $P$ for the law of $S$ and $\mu=D_X$ for the feature marginal. We write $[m]=\{1,\ldots,m\}$, $s_I$ for the subtuple indexed by $I$ in increasing order, and $s_{-i}$ for $s$ with entry $i$ removed.

\begin{definition}[Dobrushin influence matrix and coefficient]\label{def:dobrushin}
Fix conditional kernels $\kappa_i(\cdot\mid z_{-i})$ for $Z_i$ given $Z_{-i}$, defined at all configurations. The \emph{influence matrix} $A$ has diagonal zero and entries
\[
 a_{ij}=\sup_{z_{-j}=z'_{-j}}\|\kappa_i(\cdot\mid z_{-i})-\kappa_i(\cdot\mid z'_{-i})\|_{\TV}
 \quad (i\ne j),\qquad
 \|\nu-\nu'\|_{\TV}=\sup_B|\nu(B)-\nu'(B)| ,
\]
where $B$ is measurable. We require versions whose \emph{Dobrushin coefficient} satisfies
\begin{equation}\label{eq:row}
 \alpha(A)=\max_i\sum_j a_{ij}\le a<1 .
\end{equation}
\end{definition}

\paragraph{Total variation and log-influence.}
Let $B_1\sim\mathrm{Bernoulli}(u)$, $0<u<1$. With probability $a$ copy $B_1$ to $B_2$, and otherwise draw $B_2$ independently from the same law. Each influence is $a$. For $p_{ij}=\Pr(B_1=i,B_2=j)$, the log-influence of Dagan et al.~\cite[Definition~5.1, full version]{dagan} in either direction is
\[
 \frac14\log\frac{p_{11}p_{00}}{p_{10}p_{01}}
 =\frac14\log\left(1+\frac{a}{(1-a)^2u(1-u)}\right),
\]
which diverges as $u\downarrow0$ for fixed $a>0$. Independent pairs give the same gap for any even $m$.

\begin{definition}[Traces and VC dimension]\label{def:vc}
The \emph{trace} of $\HH$ on $x\in\X^\ell$ is $\operatorname{Tr}_x(\HH)=\{(h(x_i))_{i=1}^\ell:h\in\HH\}$. The class \emph{shatters} $x$ if this trace is $\{0,1\}^\ell$. Its \emph{VC dimension} is the supremum of the lengths of shattered tuples, including the empty tuple.
\end{definition}

\begin{definition}[Sample complexities]\label{def:pac}
A learner predicts $\widehat h(x)$ measurably in $S$, an independent random seed and $x$. It is \emph{proper} if $\widehat h\in\HH$. A measurable empirical risk minimizer is a proper learner attaining $\inf_{h\in\HH} L_S(h)$ on every sample.

Consider all joint laws $P$ satisfying~\eqref{eq:row} with arbitrary common marginal $D$. The uniform convergence sample complexity $m_{\HH}^{\mathrm{UC}}(\varepsilon,\delta;a)$ is the least $n$ such that $\Pr\{\Delta(S)>\varepsilon\}\le\delta$ for all $m\ge n$ and all such laws. The agnostic PAC sample complexity $m_{\HH}(\varepsilon,\delta;a)$ is the least $n$ such that for each $m\ge n$ some learner satisfies $\Pr\{\mathcal E_D(\widehat h)>\varepsilon\}\le\delta$ for all such laws. The probability includes the learner's randomness.
\end{definition}

\begin{definition}[Disagreement distance and covers]\label{def:cover}
Write $\rho(h,g)=\mu\{h\ne g\}$ for classifiers and $q(f,g)=D\{f\ne g\}$ for binary functions on $\Z$, so $q(\ell_h,\ell_g)=\rho(h,g)$. An \emph{$\varepsilon$-net} is a subset of the class whose closed $\varepsilon$-balls cover it.
\end{definition}

Put $\F=\HH\cup\{1-h:h\in\HH\}$. We say $\F$ has \emph{measurable traces} if $\{x:y\in\operatorname{Tr}_x(\F)\}$ is product measurable for each $n$ and $y\in\{0,1\}^n$. By Sauer--Shelah~\cite{sauer,shelah}, for $x\in\X^\ell$ and $\ell\ge v$,
\begin{equation}\label{eq:traces}
 |\operatorname{Tr}_x(\F)|\le2|\operatorname{Tr}_x(\HH)|\le 2\sum_{j=0}^d\binom{\ell}{j}\le 2(e\ell/v)^v.
\end{equation}

\begin{lemma}\label{lem:meas}
For $d<\infty$, measurable traces of $\F$ are equivalent to product measurability of $\Delta$ for every $m,D$. A measurable empirical risk minimizer for $\HH$ at every sample size implies both properties.
\end{lemma}
\begin{proof}
To test a pattern $y$, run the minimizer on $(x,y)$ and $(x,1-y)$ and check whether either empirical risk is zero. For a randomized rule the same test uses the probability of zero empirical risk over its seed.

Given measurable traces, $V(s,t)=\sup_{h\in\F}|L_s(h)-L_t(h)|$ is a measurable finite maximum over the traces on the concatenated sample. Complementation preserves absolute deviations. For independent $T,T'\sim D^n$ and every fixed $s$,
\[
 \Delta(s)\le \E_T V(s,T)\le\Delta(s)+\E_{T,T'} V(T,T').
\]
Indeed, average each fixed classifier for the first inequality. For the second, use the triangle inequality and the pointwise bound $\Delta(t)\le\E_{T'}V(t,T')$.

For $n\ge v$, independently swap each pair $(T_i,T'_i)$ with probability $1/2$. Conditional on the original tuples, each loss difference is an average of independent fair signs with coefficients in $[-1,1]$. By~\eqref{eq:traces} and the exponential moment bound for a finite maximum over both signs, $\E V(T,T')\le\sqrt{2\log(4(2en/v)^v)/n}\to0$. Thus $\Delta(s)=\lim_n\E_T V(s,T)$ is measurable.

Conversely, take any feature law and an independent fair label. Every risk is $1/2$, so $y\in\operatorname{Tr}_x(\F)$ exactly when $\Delta((x_i,y_i)_{i=1}^n)=1/2$.
\end{proof}

\paragraph{Measurability on the labeled space.}
The initial segments of Durst and Dudley~\cite[Proposition~2.2]{durst} illustrate the role of the labels. On $\omega_1$, the set of countable ordinals, give countable sets mass zero and their complements mass one. With $Y=0$ almost surely, the class $h_\gamma(x)=\ind\{x<\gamma\}$, $\gamma<\omega_1$, has VC dimension one and every classifier has risk zero. Yet every finite sample lies in some initial segment, so $\Delta=1$ on all samples with zero labels.

For $m\ge2$, evaluate $\Delta$ on $(x,0)$ followed by $m-1$ copies of $(x',1)$. It equals one exactly when $x<x'$. The two iterated integrals of $\ind\{x<x'\}$ are zero and one, so the relation is not product measurable. Section~\ref{sec:tests} uses measurability on the full labeled product space.

\begin{definition}[Coordinate oscillations and single-site updates]\label{def:updates}
For bounded measurable $f\colon\Z^m\to\mathbb R$ define
\[
 \omega_i(f)=\sup_{z_{-i}=z'_{-i}}|f(z)-f(z')|,\qquad
 (K_i f)(z)=\int f(z^{i\gets u})\,\kappa_i(du\mid z_{-i}),
\]
where $z^{i\gets u}$ replaces $z_i$ by $u$. Write $\omega(f)=(\omega_1(f),\ldots,\omega_m(f))$ as a row vector and let $K=m^{-1}\sum_i K_i$ denote the update at a uniformly chosen site.
\end{definition}

\noindent Write $x_+=\max\{x,0\}$. Logarithms are natural unless indicated. Universal constants $c,C$ may vary from line to line.

\section{Concentration and Comparison}\label{sec:comparison}

We derive Dobrushin comparison~\cite{dobrushin70,rebeschini} from the Poisson equation for the single-site chain~\cite{chatterjee}. Put
\[
 M=\left(1-\frac1m\right)I+\frac Am,\qquad
 R=(I-A)^{-1}=\sum_{\ell\ge0}A^\ell .
\]
The row sums of $M$ and $R$ are at most $1-b/m$ and $1/b$, respectively. Each $K_i$ preserves $P$. For $j\ne i$, changing $z_j$ changes the integrand in $K_i f$ by at most $\omega_j(f)$ and the integral through the kernel by at most $a_{ij}\omega_i(f)$. Since $\omega_i(K_i f)=0$, we get $\omega(K f)\le\omega(f)M$ coordinatewise. Changing coordinates one by one gives
\begin{equation}\label{eq:contraction}
 \|K^k f-Pf\|_\infty\le\|\omega(f)M^k\|_1
 \le (1-b/m)^k\|\omega(f)\|_1,\qquad Pf=\int f\,dP .
\end{equation}
For bounded measurable $f$, the Poisson operator $\mathcal T f=m^{-1}\sum_{k\ge0}(K^k f-Pf)$ is therefore defined by a uniformly convergent series. Telescoping and $m^{-1}\sum_{k\ge0}M^k=R$ give
\begin{equation}\label{eq:poisson}
 \sum_j(I-K_j)\mathcal T f=f-Pf,\qquad \omega(\mathcal T f)\le\omega(f)R .
\end{equation}

\begin{lemma}[Comparison and bounded differences]\label{lem:comparison}
For a density $W\ge0$ with $PW=1$, set $d_j=\tfrac12 P|W-K_jW|$. For bounded measurable $f$,
\begin{align}
 |P(Wf)-Pf|&\le\sum_{i,j}\omega_i(f)R_{ij}d_j ,\label{eq:compare}\\
 \log P e^{\lambda(f-Pf)}&\le\tfrac18\lambda^2\,\omega(f)R\omega(f)^\top
 \qquad(\lambda\in\mathbb R).\label{eq:bounded}
\end{align}
\end{lemma}
\begin{proof}
Since $K_j$ is conditional expectation, \eqref{eq:poisson} gives
$P(Wf)-Pf=\sum_j P[(W-K_jW)\mathcal T f]$.
Conditionally on $S_{-j}$, the positive and negative parts of $W-K_jW$ have equal means. Thus the $j$th term is bounded in absolute value by $d_j\omega_j(\mathcal T f)$, proving~\eqref{eq:compare}.

Now put $W=e^{\lambda f}/Pe^{\lambda f}$. At fixed $S_{-j}$ the ratio $W/K_jW$ has conditional mean one and lies in $[l,u]$ with $u/l\le e^{|\lambda|\omega_j(f)}$. Bounding $(x-1)_+$ by its chord on this interval gives a conditional mean absolute deviation from one of at most
\[
 2\frac{(u-1)(1-l)}{u-l}\le 2\frac{\sqrt u-\sqrt l}{\sqrt u+\sqrt l}
 \le2\tanh(|\lambda|\omega_j(f)/4)
\]
when $u>l$, and zero otherwise. Hence $d_j\le|\lambda|\omega_j(f)/4$. The derivative of the left side of~\eqref{eq:bounded} is $P(Wf)-Pf$. Integrate~\eqref{eq:compare} from zero to $\lambda$.
\end{proof}

Paulin~\cite[Theorem~3.1]{paulin} treats self-bounding functions under bounds on both row and column sums. For counts, retaining the exact change in each conditional probability gives the following rate under~\eqref{eq:row}.

\begin{lemma}[Deviations of a single count]\label{lem:concentration}
Let $N_B=\sum_i\ind\{Z_i\in B\}$ for a measurable set $B$ of mass $\alpha=D(B)\in(0,1)$. With $H(x)=-x\log x-(1-x)\log(1-x)$ and $0\log0=0$, put
\[
 J_{a,\alpha}(x)=\frac{H(b\alpha+ax)-bH(\alpha)-aH(x)}a\qquad(0\le x\le1).
\]
At $a=0$ take $J_{0,\alpha}(x)=D_{\rm KL}(\mathrm{Ber}(x)\|\mathrm{Ber}(\alpha))$ by continuity. Then
\begin{equation}\label{eq:count-rate}
 \Pr\{N_B/m\le x\}\le e^{-mJ_{a,\alpha}(x)}\quad(x\le\alpha),\qquad
 \Pr\{N_B/m\ge x\}\le e^{-mJ_{a,\alpha}(x)}\quad(x\ge\alpha).
\end{equation}
\end{lemma}
\begin{proof}
Put $J=J_{a,\alpha}$ and $L(x)=\log(x/(1-x))$. Then $J(\alpha)=0$ and $J'(x)=L(x)-L(b\alpha+ax)$. Since $z=b\alpha+ax$ satisfies $z(1-z)>ax(1-x)$, we have $J''(x)>0$. Let $u=(J')^{-1}\colon\mathbb R\to(0,1)$.

For $I_j=\ind\{Z_j\in B\}$ and $s\in[0,\infty)^m$ put $F(s)=-\log P e^{-\sum_j s_j I_j}$ and let $W=e^{F(s)-\sum_j s_j I_j}$. Then $v_j=\partial_jF(s)=P(WI_j)\in(0,1)$. At site $j$ the tilted conditional probability $x_j=K_j(WI_j)/K_jW$ satisfies
\[
 K_j I_j-x_j=g_{s_j}(x_j),\qquad
 g_t(x)=\frac{e^t x}{1+(e^t-1)x}-x.
\]
The tilt is constant on each of $B$ and $B^c$, so $d_j=P[Wg_{s_j}(x_j)]\le g_{s_j}(v_j)$ by concavity. Choose $j$ maximizing $g_{s_j}(v_j)$. By~\eqref{eq:compare} for $I_j$ and the row bound,
\[
 b(\alpha-v_j)\le g_{s_j}(v_j)
 \quad\Longrightarrow\quad L(b\alpha+av_j)\le L(v_j)+s_j
 \quad\Longrightarrow\quad v_j\ge u(-s_j).
\]
Start at $s=T\mathbf1$, $T>0$. At each step reduce a maximizing coordinate by $h=T/n$ until reaching zero. Such a coordinate is positive when $s\ne0$ since $0<v_i<1$ for all $i$. By concavity of $F$,
$F(s)-F(s-he_j)\ge h\,v_j\ge h\,u(-s_j)$, where $e_j$ is the $j$th coordinate vector. Each coordinate visits the same grid. Summing and taking $n\to\infty$ gives $F(T\mathbf1)\ge m\int_0^T u(-t)\,dt$.

Applying this to $B$ and $B^c$ gives, for all $\lambda\in\mathbb R$,
\begin{equation}\label{eq:dual}
 \log P e^{\lambda(N_B-m\alpha)}
 \le m\int_0^\lambda (u(t)-\alpha)\,dt
 =m\bigl[\lambda(u(\lambda)-\alpha)-J(u(\lambda))\bigr].
\end{equation}
Here $J_{a,1-\alpha}(x)=J(1-x)$ and the equality follows by differentiation. Chernoff's inequality at $\lambda=J'(x)$ gives~\eqref{eq:count-rate}, including the endpoints by continuity.
\end{proof}

With $u,L$ as in the proof, $L'(x)\ge1/x$ gives $|t|\ge b|u(t)-\alpha|/\max\{u(t),\alpha\}$. Thus $|u(t)-\alpha|\le\alpha|t|/(b-|t|)$ for $|t|<b$. By~\eqref{eq:dual}, $\log P e^{\lambda(N_B-m\alpha)}\le m\alpha\lambda^2/(2(b-|\lambda|))$ for $|\lambda|<b$. Taking $\lambda=\pm b/(1+\sqrt{N\alpha/(2y)})$ gives, for $y>0$,
$\Pr\{|N_B/m-\alpha|>\sqrt{2\alpha y/N}+y/N\}\le2e^{-y}$, also true for $\alpha=0,1$ by determinism. Write $M_S f=(P_m-D)f$. Applying the bound to $\{f>g\}$ and $\{g>f\}$ for binary $f,g$ gives
\begin{equation}\label{eq:increment}
 \Pr\left\{|M_S(f-g)|>C\left(\sqrt{\frac{q(f,g)y}{N}}+\frac yN\right)\right\}
 \le 4e^{-y}.
\end{equation}

\begin{lemma}[Replacing one observation]\label{lem:replace}
Let $J\subseteq[m]$ and $i\notin J$. For bounded measurable functions with $0\le F(u,z)\le G(u)$ on $\Z^{|J|}\times\Z$,
\begin{equation}\label{eq:replace}
 \E F(S_J,Z_i)\le
 \E\int F(S_J,z)\,D(dz)+\E G(S_J)\sum_{j\in J}R_{ij}.
\end{equation}
\end{lemma}
\begin{proof}
Apply~\eqref{eq:poisson} to $f_u(s)=F(u,s_i)$, then substitute $u=S_J$ and take expectations. The series for $\mathcal T f_u$ is jointly measurable in $(u,s)$. For $j\notin J$ the term $[(I-K_j)\mathcal T f_u](S)$ has conditional mean zero given $S_{-j}$. For $j\in J$ it is at most $\omega_j(\mathcal T f_u)\le G(u)R_{ij}$.
\end{proof}

\section{Finite Covers and Rare Disagreements}\label{sec:cover}

\begin{lemma}\label{lem:net}
For $0<\varepsilon\le1$, every subclass of $\F$ has an $\varepsilon$-net in $\rho$ of size at most $B_d(\varepsilon)=2e(d+1)(2e/\varepsilon)^d$.
\end{lemma}
\begin{proof}
For any finite packing at distances $>\varepsilon$, some sample from $\mu$ preserves these inequalities by the law of large numbers. Apply Haussler's bound~\cite[Theorem~1]{haussler} to traces from $\HH$ and their complements separately. Both have VC dimension at most $d$. A maximal packing is a net.
\end{proof}

Let $A_\ell\subseteq\Z^\ell$ be symmetric measurable sets for $0\le\ell\le m$, with $A_0$ containing the empty tuple. Call the tests \emph{hereditary} if deleting any entry from an accepted tuple leaves an accepted tuple. Write
\[
 H(S)=\max\{|I|:I\subseteq[m],\ S_I\in A_{|I|}\}.
\]

\begin{lemma}[Exponential moment bound]\label{lem:rare}
Suppose the tests are hereditary and $p_\ell=D^\ell(A_\ell)\le B\gamma^\ell$ for every $\ell$, with $B\ge1$ and $\gamma>0$. Then for $t>0$,
\begin{equation}\label{eq:moment}
 \E(1+t e^{-at/b})^{H(S)}\le B e^{tm\gamma}.
\end{equation}
\end{lemma}
\begin{proof}
In each remaining principal submatrix of $R$, the average column sum is at most $1/b$ by the row bound. Repeatedly remove a site with column sum at most $1/b$. Since $R_{jj}\ge1$, the removal order $\prec$ satisfies
\begin{equation}\label{eq:col}
 \sum_{i:\,j\prec i}R_{ij}\le 1/b-1=a/b\qquad(j\in[m]).
\end{equation}

For $I\subseteq[m]$ put $w_i(I)=\sum_{j\in I:\,j\prec i}R_{ij}$ and $c_i(I)=\gamma+w_i(I)$. Processing $I$ in reverse order gives
\begin{equation}\label{eq:deletion}
 \Pr\{S_I\in A_{|I|}\}
 \le\sum_{J\subseteq I} p_{|J|}\prod_{i\in I\setminus J}w_i(I)
 \le B\prod_{i\in I}c_i(I).
\end{equation}
Indeed, at site $i$ the later sites have either been deleted or replaced by independent draws. Take $F$ in Lemma~\ref{lem:replace} to be the acceptance indicator averaged over these draws, and $G$ the same average with $i$ deleted. Heredity gives $F\le G$. The integral in~\eqref{eq:replace} replaces $i$ by an independent draw. The error term deletes $i$ at cost $w_i(I)$. Iteration gives the first inequality, with $J$ indexing the retained draws.

Set $z=t e^{-at/b}$. Every subset of a largest accepted set is accepted. Expanding $(1+z)^{H(S)}$ and using $\sum_i c_i(I)\le m\gamma+a|I|/b$ from~\eqref{eq:col}, we obtain
\[
 \E(1+z)^{H(S)}
 \le B\sum_{I\subseteq[m]}\prod_{i\in I}z c_i(I)
 \le B e^{tm\gamma}\sum_{I\subseteq[m]}
       e^{-t\sum_i c_i(I)}\prod_{i\in I}t c_i(I).
\]
The last sum is at most one. Sum the membership decisions in reverse order. At site $i$ the value $x=t c_i(I)$ depends only on earlier decisions, so the two choices contribute the factor $e^{-x}(1+x)\le1$.
\end{proof}

\section{Uniform and Relative Deviations}\label{sec:tests}

Measurability of $\Delta$ at a single sample size and marginal lets us enlarge the traces of $\F$ to a measurable family with polynomial growth.

\begin{lemma}[Measurable trace envelope]\label{lem:patterns}
Suppose $m\ge C_0v$ and $\Delta$ is product measurable for the given $m,D$. To each finite feature tuple $x\in\X^\ell$ we can assign a family $\mathcal A(x)\supseteq\operatorname{Tr}_x(\F)$ with
\[
 \log |\mathcal A(x)|\le Cv\log(e\ell/v)\qquad(\ell\ge v).
\]
For each pattern $y$, membership $y\in\mathcal A(x)$ is measurable in $x$. Permuting coordinates permutes the family, and $y_I\in\mathcal A(x_I)$ whenever $y\in\mathcal A(x)$ and $I\subseteq[\ell]$.
\end{lemma}
\begin{proof}
Set $n=4096v$. We construct a symmetric measurable test on $5n$ labeled points that accepts every pattern realized by $\F$ and rejects at least one labeling of each feature tuple. Given such a test, let $\mathcal A(x)$ consist of patterns passing the test on every $5n$-subset of coordinates. This family has the required closure properties and shatters no $5n$ coordinates. Sauer--Shelah gives the bound for $\ell\ge5n$, and $2^\ell$ suffices for shorter tuples.

Write $q_h=1-L_D(h)$, $\widehat q_t(h)=1-L_t(h)$ and let $\bar t$ flip the labels in $t$. For $1\le|t|\le6n$ evaluate $\Delta$ on $\lfloor m/|t|\rfloor$ copies of $t$ padded to length $m$ with a fixed point. By symmetry of $\F$, the resulting measurable function $\widetilde\Delta$ satisfies
\[
 \left|\widetilde\Delta(t)-\sup_{h\in\F}(q_h-\widehat q_t(h))\right|
 \le\zeta:=6n/m\le10^{-3}
\]
for large enough $C_0$. Draw independent $T,T'\sim D^{2n}$. For $|s|=5n$ put
\[
 B(s)=\E_T\max_{I\subseteq[2n]:\,|I|=n}\widetilde\Delta(\bar s,T_I).
\]
Accept $s$ if $\max\{B(s),B(\bar s)\}\ge0.49$. This test is measurable and symmetric. If $s$ is realizable, flip its labels if needed so that a realizing $h\in\F$ has $q_h\ge1/2$. The minimum accuracy of $h$ on $n$ entries of $T$ is $(2\widehat q_T(h)-1)_+$. Thus
\[
 B(s)\ge q_h-\tfrac16\E(2\widehat q_T(h)-1)_+-\zeta
 \ge q_h-\tfrac16(2q_h-1)-\frac1{6\sqrt{2n}}-\zeta>0.49,
\]
using $\Var(\widehat q_T(h))\le1/(8n)$.

To find a rejected labeling, put $J(T)=\E_{T'}\widetilde\Delta(T,\bar T')$. For fixed $T,T'$, the unpadded supremum is at most $1/2+\tfrac12\max_{h\in\F}(\widehat q_{T'}(h)-\widehat q_T(h))$. Average over independent swaps of corresponding pairs as in Lemma~\ref{lem:meas}, then integrate the measurable test. By~\eqref{eq:traces},
\[
 \E J(T)\le\tfrac12+\tfrac12\sqrt{\frac{\log(2(4en/v)^v)}{n}}+\zeta<0.53 .
\]
For each $h\in\F$, $2J(T)\ge3q_h-\widehat q_T(h)-1-2\zeta$. Since $2\widehat q_T(h)\le1+\widehat q_{T_I}(h)$, this bounds $q_h-\widehat q_{T_I}(h)/6$ by $1/2+2(J(T)+\zeta)/3$. Since $\widehat q_{\bar s}(h)=L_s(h)$, allowing for padding gives
\[
 B(s)\le\tfrac12+\tfrac23\E J(T)-\tfrac56\min_{h\in\F} L_s(h)+\tfrac53\zeta .
\]
For any fixed features, independent fair labels give $\min_{h\in\F}L_s(h)\le0.45$ with probability at most $2(5en/v)^v e^{-2(0.05)^2\cdot5n}<1$ by Hoeffding's inequality and~\eqref{eq:traces}. Choose a labeling with minimum error above $0.45$. Its flip has the same minimum error, so both test values are below $0.49$.
\end{proof}

Write $\mathcal L=\{\ell_h:h\in\F\}\cup\{0\}$ and $\mathcal C=\{\{f\ne g\}:f,g\in\mathcal L\}$. We now test whether a tuple lies in a disagreement set of small mass.

\begin{lemma}[Rare disagreements]\label{lem:envelope}
Under the assumptions of Lemma~\ref{lem:patterns}, or whenever $\F$ has measurable traces, for each $0<\eta\le1/4$ and $\ell\ge1$ there is a symmetric measurable $E_\ell(\eta)\subseteq\Z^\ell$ with
\begin{equation}\label{eq:envelope}
 \bigcup_{C\in\mathcal C:\,D(C)\le\eta} C^\ell\subseteq E_\ell(\eta),
 \qquad D^\ell(E_\ell(\eta))\le\eta^{-\kappa v}(C_1\eta)^\ell
\end{equation}
for universal $C_1,\kappa$. With measurable traces one can take $\kappa=2$.
\end{lemma}
\begin{proof}
On a labeled tuple of length $s\ge v$, turn the patterns in $\mathcal A(x)$ into loss vectors by comparing them to the labels. Adjoin the zero vector and take pairwise disagreements. This gives a measurable family containing every trace of $\mathcal C$, of size at most $(1+|\mathcal A(x)|)^2\le(C s/v)^{\kappa v}$. For measurable traces use $\mathcal A(x)=\operatorname{Tr}_x(\F)$ and~\eqref{eq:traces}.

For $\ell\ge v$ draw $W\sim D^L$, $L=\lceil\ell/\eta\rceil$. Include $z\in\Z^\ell$ in $E_\ell(\eta)$ if the family on $(z,W)$ contains $(1^\ell,0^L)$ with probability at least $(1-\eta)^L$ over $W$. For $z\in C^\ell$ the pattern occurs whenever $W$ misses $C$, proving the inclusion. Under independent sampling all choices of the $\ell$ marked positions are equally likely, so
\[
 D^\ell(E_\ell(\eta))\le (1-\eta)^{-L}
 \frac{(C(\ell+L)/v)^{\kappa v}}{\binom{\ell+L}{\ell}}
 \le\eta^{-\kappa v}(C_1\eta)^\ell .
\]
Here $\ell/L\le\eta$, $\eta L\le2\ell$ and $v\log(\ell/v)\le\ell$. For $\ell<v$ use the whole space.
\end{proof}

\begin{proof}[Proof of Theorem~\ref{thm:main}]
Suppose $N\ge v$ and $m\ge C_0v$. For $0<\eta\le1/4$ accept a tuple if every nonempty subtuple of length $j$ belongs to $E_j(\eta)$ from Lemma~\ref{lem:envelope}. Write $H_\eta$ for the largest accepted size. Every $C\in\mathcal C$ with $D(C)\le\eta$ satisfies $mP_m(C)\le H_\eta$. The tests are hereditary, so~\eqref{eq:moment} and Markov's inequality give, for any $t>0$, with probability at least $1-\delta$,
\begin{equation}\label{eq:rare-tail}
 H_\eta\log(1+t e^{-at/b})
 \le C_1tm\eta+\kappa v\log(1/\eta)+\tau.
\end{equation}

For integers $j\ge0$ with $a2^j\le1$ set $z_j=U2^{-j}$ and $t_j=b2^j$. If $z_j\le1/4$, use~\eqref{eq:rare-tail} at $(\eta,t)=(z_j,t_j)$ with failure probability $\delta 2^{-j-2}$. Since $mt_jz_j=NU$ and
$\log(1+t_je^{-at_j/b})\ge b\log(1+2^j/e)\ge cb(1+j)$, simultaneously
\[
 \omega_S(z_j)\le z_j+H_{z_j}/m
 \le C\frac{NU+vj}{N(1+j)}
 \le C'\left(\frac{U}{1+j}+\frac vm\right).
\]
Here $\log(1/z_j)\le\log(N/v)+j$ and $j\ge1$ implies $b\ge1/2$. The final bound also holds for $\omega_S(\min\{1,z_j\})$ when $z_j>1/4$, since $U/(1+j)\ge z_j$. For $r\le U$ and $\max\{a,r\}>0$ take $j=\lfloor\log_2(1/\max\{a,r/U\})\rfloor$. Then $z_j\ge r$ and $1+j\asymp L_a(r)$, proving~\eqref{eq:relative} on these scales. For $a=r=0$ use all $j$ and pass to the limit.

For the remaining scales assume $U<1$ and set
\[
 \phi(r)=\sqrt{\frac{r[v\log(e/r)+\tau]}N},\qquad
 r_j=64^{-j},\qquad J=\lfloor\log_{64}(1/U)\rfloor .
\]
For each $0\le j\le J$, take an $r_{j+1}$-net $\mathcal N_j$ of $\mathcal L_{\HH}$ in $q$ by applying Lemma~\ref{lem:net} to $\HH$ and adjoining zero. Then $\log|\mathcal N_j|\le C_2v\log(e/r_j)$. Apply~\eqref{eq:increment} within each net with $y_j=C_3[v\log(e/r_j)+\tau]$. For large $C_3$ the total failure probability is at most $4\sum_{j=0}^J|\mathcal N_j|^2e^{-y_j}\le\delta/2$.

Intersect these finite comparisons with the preceding count bounds. For $f,g\in\mathcal L_{\HH}$ with $q(f,g)\le r_j$, choose centers $f',g'\in\mathcal N_j$ within $r_{j+1}$. Then $q(f',g')\le r_j+2r_{j+1}\le2r_j$. Since $y_j/N\le C_3U\le C_3r_j$, \eqref{eq:increment} gives $|M_S(f'-g')|\le C\phi(r_j)$. Each approximation contributes at most $\omega_S(r_{j+1})$, so
\begin{equation}\label{eq:recursion}
 \omega_S(r_j)\le2\omega_S(r_{j+1})+C\phi(r_j)
 \qquad(0\le j\le J).
\end{equation}
Now $r_{J+1}<U\le r_J$ and, for $z=NU/v$,
\[
 \frac{\phi(U)^2}{U^2}=1-\frac{\log z}{z}\ge1-\frac1e,\qquad
 \frac{2\phi(r_{j+1})}{\phi(r_j)}\le\frac{\sqrt{1+\log64}}4<\frac35.
\]
Hence $\omega_S(r_{J+1})\le CU\le C'\phi(r_J)$ by monotonicity of $\phi$. Backward induction in~\eqref{eq:recursion} gives $\omega_S(r_j)\le C''\phi(r_j)$ for $0\le j\le J$. For $U<r\le1$ choose $r\le r_j<64r$, so $\phi(r_j)\le8\phi(r)$. This proves~\eqref{eq:relative} for $r>U$ as $\omega_S(1)\le2$.

If $m<C_0v$ and $N\ge v$, use $\omega_S(r)\le2$ and $v/m>1/C_0$. At $a=0$ the bound at zero holds almost surely by taking $\delta\downarrow0$. With measurable traces and $d\ge1$ one even has $\omega_S(0)\le2d/m$ almost surely. Indeed, for $s=2d+1$ the set $\bigcap_{j\ge2}E_s(2^{-j})$ is $D^s$-null by~\eqref{eq:envelope} with $\kappa=2$, and contains $C^s$ for every null disagreement $C$. Almost surely no $s$-subtuple belongs to it.

Since $\Delta\le\omega_S(1)$ and $U\le2\sqrt{v/N}+\tau/N$, integration gives $\E\Delta\le C\sqrt{v/N}$, also true for $N<v$ since $\Delta\le1$.

Finally $\omega_i(\Delta)\le1/m$, so $\omega(\Delta)R\omega(\Delta)^\top\le1/N$. By~\eqref{eq:bounded} and Chernoff's inequality, $\Pr\{\Delta>\E\Delta+t\}\le e^{-2Nt^2}$ for $t>0$. Use failure probability $\delta/2$ for each bound. The extra $\log2$ in $\tau$ is absorbed by $C$ since $v\ge1$ and $L_a(r)$ is nondecreasing in $U$.
\end{proof}

\section{Sharpness}\label{sec:sharp}

The lower bounds in Theorems~\ref{thm:pac} and~\ref{thm:local} use a P\'olya urn~\cite{blackwell}. For a fixed classifier, it maximizes the variance of the empirical risk and attains the exponent in~\eqref{eq:count-rate} asymptotically.

For $m\ge2$ and $0<a<1$, put $\nu=(m-1)b/a$. With $\delta_z$ denoting unit mass at $z$, draw successively from
\begin{equation}\label{eq:urn}
 \Pr(Z_{r+1}\in\cdot\mid Z_1,\ldots,Z_r)
 =\frac{\nu D+\sum_{i=1}^r\delta_{Z_i}}{\nu+r}
 \qquad(0\le r<m).
\end{equation}
For a finite measurable partition with cell masses $p_j$, a specific sequence of cell indices with counts $n_j$ has probability
\begin{equation}\label{eq:cell-law}
 \frac{\prod_j(\nu p_j)^{\overline{n_j}}}{\nu^{\overline m}},
 \qquad x^{\overline k}=\prod_{i=0}^{k-1}(x+i).
\end{equation}
Thus the sample is exchangeable with marginal $D$. Formula~\eqref{eq:urn} at $r=m-1$ gives a conditional kernel at each site. Each off-diagonal influence is $1/(\nu+m-1)$, so every row sums to $a$. For $a=0$ or $m=1$ use independent draws and read the formulas at $\nu=\infty$.

\begin{proposition}\label{prop:variance}
Let $m\ge2$ and let $B\subseteq\Z$ be measurable with $\alpha=D(B)$. Under~\eqref{eq:row},
\begin{equation}\label{eq:sharpvar}
 \Var\left(\frac{N_B}{m}\right)
 \le \frac{\alpha(1-\alpha)}{m}
        \frac{m-1+a}{(m-1)(1-a)+a}.
\end{equation}
Equality holds if and only if $(\ind\{Z_i\in B\})_{i=1}^m$ has the same law as under the urn~\eqref{eq:urn}. For fixed $D$ and $a$, the urn is the unique joint law attaining equality for every measurable $B$.
\end{proposition}

\begin{proof}
Each $K_i$ is a conditional expectation, so $K$ is self-adjoint on $L^2(P)$. For bounded centered $f$ with $\|f\|_2=1$, repeated Cauchy--Schwarz and~\eqref{eq:contraction} give
\[
 \langle f,Kf\rangle\le\langle f,K^{2^k}f\rangle^{1/2^k}
 \le (1-b/m)\|\omega(f)\|_1^{1/2^k}.
\]
Letting $k\to\infty$ and expanding $m\langle f,(I-K)f\rangle$ yields the Poincar\'e inequality~\cite{wu}, $b\Var f\le\sum_i\E\Var(f\mid Z_{-i})$, after rescaling.

Put $I_i=\ind\{Z_i\in B\}$, $F_i=I_i-\alpha$, $F=\sum_iF_i$, $V=\E F^2$ and $s=m\alpha(1-\alpha)$. By Poincar\'e, $\sum_i\|K_iF_i\|_2^2\le s-bV$. Since $F-F_i$ is measurable given $Z_{-i}$, Cauchy--Schwarz gives
\[
 (V-s)^2=\left(\sum_i\E[(K_iF_i)(F-F_i)]\right)^2
 \le(s-bV)\bigl(s+(m-2)V\bigr).
\]
Canceling $s^2$ gives $[1+(m-2)b]V\le(m-b)s$, proving~\eqref{eq:sharpvar}. At equality with $s>0$, $K_iF_i=(V-s)(F-F_i)/(s+(m-2)V)=a(F-F_i)/(m-1)$. Thus $\Pr(Z_i\in B\mid Z_{-i})=b\alpha+\tfrac{a}{m-1}\sum_{j\ne i}I_j$ almost surely, also true for $s=0$. Conditioning on $(I_j)_{j\ne i}$ gives the same formula, so the indicator vector is stationary for the binary urn's random single-site update. By~\eqref{eq:contraction} this update has a unique stationary law. Conversely, under the urn, distinct indicators have covariance $\alpha(1-\alpha)/(1+\nu)$ by~\eqref{eq:urn}, giving equality.

If equality holds for every $B$, integrating the conditional probability formula over events in $\sigma(Z_{-i})$ shows that the urn update at site $i$ preserves $P$ on measurable rectangles, hence on the product $\sigma$-algebra. Thus $P$ is stationary for the urn's random single-site update and equals the urn law by~\eqref{eq:contraction}.
\end{proof}

For $m\ge2$, $0<\alpha<1$ and $0\le k\le m$, put $x=k/m$. The urn satisfies
\begin{equation}\label{eq:local-rate}
 \Pr_{\rm urn}\{N_B=k\}\ge \frac{b^2\alpha(1-\alpha)}{m+1}\,e^{-(m-1)J_{a,\alpha}(x)} .
\end{equation}
Write $\ell_p(t)=\log(bp+at)$ for $0<p\le1$ and $S_p(k)=\sum_{i=0}^{k-1}\ell_p(i/(m-1))$. By~\eqref{eq:cell-law}, the log probability is $\log\binom mk+S_\alpha(k)+S_{1-\alpha}(m-k)-S_1(m)$. Since $\ell_p\le0$ is increasing, a right sum up to $(k-1)/(m-1)\le x$ for $k\ge1$ and a left sum with $\ell_1(1)=0$ give
\[
 S_p(k)\ge\log(bp)+(m-1)\int_0^x \ell_p(t)\,dt,\qquad
 S_1(m)\le(m-1)\int_0^1 \ell_1(t)\,dt .
\]
The integrals combine to $-J_{a,\alpha}(x)-H(x)$. Also $\binom mk\ge e^{mH(x)}/(m+1)$ since $k$ is a mode of the binomial law with parameters $m,x$. This proves~\eqref{eq:local-rate}. For fixed $a,\alpha,x$, taking $k=\lfloor mx\rfloor$ in the lower tail or $\lceil mx\rceil$ in the upper tail gives the exponent in~\eqref{eq:count-rate} by continuity.

At zero, $J_{a,\alpha}(0)=\int_0^1(\ell_1-\ell_{1-\alpha})\,dt$. Summing this decreasing integrand at $i/(m-1)$ for $0\le i<m$ and using~\eqref{eq:count-rate} gives
\[
 (1-\alpha)e^{-(m-1)J_{a,\alpha}(0)}\le\Pr_{\rm urn}\{N_B=0\}\le e^{-mJ_{a,\alpha}(0)}.
\]

\begin{proof}[Proof of Theorem~\ref{thm:pac}]
As in the independent case~\cite{kontorovich}, fix points $x_1,\ldots,x_d$ shattered by $\HH$. For $1\le k\le d$, $0<\gamma<1$ and $\sigma\in\{-1,1\}^k$, let $D_\sigma$ choose $j$ uniformly from $[k]$, set $X=x_j$ and draw $Y\sim\mathrm{Bernoulli}((1+\gamma\sigma_j)/2)$. Since $\HH$ realizes the optimal labels, every binary rule $h$ has
\[
 \mathcal E_{D_\sigma}(h)=\frac{\gamma}{k}
 \sum_{j=1}^k\ind\{2h(x_j)-1\ne\sigma_j\}.
\]
Run~\eqref{eq:urn} on $(j,Y)$ and map $j$ to $x_j$. For fixed $j$, let $P_z$ be the sample law obtained by replacing only $\gamma\sigma_j$ by $z\in(-1,1)$. Write $\E_0$ for expectation under $P_0$. Put $w=\nu/(2k)$. If draw $t$ is $(j,y)$ with $\ell$ earlier occurrences of this pair, set $U_t=(2y-1)w/(w+\ell)$, taking the fraction as one for independent draws. Otherwise set $U_t=0$. By~\eqref{eq:urn}, $dP_z/dP_0=\prod_t(1+zU_t)$. For $T=\sum_t U_t$ and $V=\sum_t U_t^2$, the coefficient of $z^2$ in $\E_0\prod_t(1+zU_t)=1$ gives $\E_0 T^2=\E_0 V$. For finite $w$,
\begin{equation}\label{eq:urn-sum}
 \sum_{\ell=0}^{n-1}\frac{w^2}{(w+\ell)^2}
 \le w(w+1)\sum_{\ell=0}^{n-1}\left(\frac1{w+\ell}-\frac1{w+\ell+1}\right)
 =\frac{(w+1)n}{w+n}.
\end{equation}
Each label at $j$ has expected count $m/(2k)$ under $P_0$. By concavity in $n$,
\[
 \E_0 V\le\frac{m(\nu/k+2)}{\nu+m}\le 2+\frac Nk=:M_k,
 \qquad \frac{\nu m}{\nu+m}=\frac{N(m-1)}{m-b}\le N.
\]
For independent draws $\E_0 V=m/k\le M_k$.

Pair the $i$th occurrences of $(j,1)$ and $(j,0)$ for every possible $i$. Their $U_t$ values cancel in every odd power, and all unpaired nonzero terms have the same sign. Thus $\left|\sum_t U_t^{2i+1}\right|\le |T|$ and $\sum_t U_t^{2i+2}\le V$ for $i\ge0$. Expanding the log likelihoods in powers of $\gamma$ gives
\[
 \min_{\pm}\log\frac{dP_{\pm\gamma}}{dP_0}
 \ge \tfrac12 V\log(1-\gamma^2)-|T|\operatorname{arctanh}\gamma .
\]
Set $x=\gamma\sqrt{M_k}$. Under equal priors, the minimum error in testing the sign satisfies
\begin{equation}\label{eq:sign-error}
 \frac12\E_0\min_\pm\frac{dP_{\pm\gamma}}{dP_0}
 \ge \frac12(1-\gamma^2)^{M_k/2}e^{-\sqrt{M_k}\operatorname{arctanh}\gamma}
 \ge \frac12\exp\left(-\frac{x+x^2/2}{1-\gamma^2}\right).
\end{equation}
The first bound uses Jensen's inequality and $\E_0|T|\le\sqrt{M_k}$. The second uses $\operatorname{arctanh}\gamma\le\gamma/(1-\gamma^2)$ and $-\log(1-\gamma^2)\le\gamma^2/(1-\gamma^2)$.

Set $\gamma=\min\{1,\sqrt{ks/N}\}/16$ for $s\ge1$. Then $x^2\le(2+s)/256$, so~\eqref{eq:sign-error} gives error at least $e^{-s/4}/2$. Take $k=d$, $s=1$ and independent fair signs. The fraction $W$ of sign errors satisfies $3/8\le\E W\le1/8+(7/8)\Pr(W\ge1/8)$. Thus some $\sigma$ gives $\Pr(W\ge1/8)\ge2/7$ and excess risk $\gamma W$. For $k=1$ and $s=\tau$, some sign gives excess risk $\gamma$ with probability at least $e^{-\tau/4}/2>\delta$. The larger threshold proves~\eqref{eq:agnostic} with $c=1/256$.

For measurable empirical risk minimization, Lemma~\ref{lem:meas} and~\eqref{eq:main} give
$m_{\HH}(\varepsilon)\le m_{\HH}^{\mathrm{UC}}(\varepsilon/2)\le 1+(\sqrt{2\tau}+2C\sqrt d)^2/(b\varepsilon^2)$. This yields the upper bounds in~\eqref{eq:squeeze} and, together with~\eqref{eq:agnostic}, proves~\eqref{eq:pac} for $\varepsilon\le c/2$.

Now take $m=m_{\HH}(\varepsilon)$ and $k=1$. For $\gamma>\varepsilon$ a wrong sign incurs excess risk $\gamma$, so the PAC guarantee bounds the testing error by $\delta$. Letting $\gamma\downarrow\varepsilon$ in~\eqref{eq:sign-error} gives
\[
 2(1-\varepsilon^2)(\tau-\log2)\le x^2+2x,\qquad x=\varepsilon\sqrt{N+2}.
\]
Since $x+1\le\varepsilon\sqrt N+2$, this proves~\eqref{eq:squeeze}. Apply~\eqref{eq:squeeze} at $\varepsilon$ and $2\varepsilon$ and divide by $\sqrt\tau$ to obtain~\eqref{eq:constants}.
\end{proof}

For the next two lemmas let $P_p$ be the binary urn law~\eqref{eq:urn} with success probability $p$, $Y$ the number of successes and $\widehat p=Y/m$.

\begin{lemma}[Sparse counts]\label{lem:sparse}
For an integer $1\le q\le m/4$ with $mp\le q/32$,
\begin{equation}\label{eq:sparse}
 P_p\{Y\ge q\}\ge\frac{Np}{2}e^{-2mp}
 \left(a^2+\frac{Np}{4q}\right)^{2q}.
\end{equation}
\end{lemma}
\begin{proof}
For $q\le t<2q$, use exchangeability to put the $m-t$ failures first. Their probability is at least $(1-p)^{m-t}\ge e^{-2mp}$. Multiplying by the probability of the remaining successes and by $\binom mt$ gives
\[
 P_p\{Y=t\}\ge e^{-2mp}\frac{Np}{t}
 \prod_{i=1}^{t-1}\frac{(m-i)(\nu p+i)}{i(\nu+m-1-i)} .
\]
For $1\le i<2q\le m/2$, $(m-i)/(\nu+m-1-i)\ge a/(2-a)\ge a^2$. The part containing $\nu p$ is at least $bp(m-i)/i\ge Np/(4q)$. These bounds extend to $a=0$ by continuity. Since $a^2+Np/(4q)\le a^2+b/128\le1$, summing over $t$ proves~\eqref{eq:sparse}.
\end{proof}

\begin{lemma}[Moderate deviations]\label{lem:urn-tail}
If $0<p\le1/4$ and $y_0\le y\le Np$, then
\[
 P_p\{\widehat p-p\ge c\sqrt{py/N}\}\ge e^{-y/2}
\]
for universal constants $c>0$ and $y_0\ge1$.
\end{lemma}
\begin{proof}
Let $\ell(s)$ be the log likelihood under $P_s$. For $p\le s\le q\le2p$, the success contribution to $\E_{P_q}[-\ell''(s)]$ is bounded using~\eqref{eq:cell-law}, \eqref{eq:urn-sum} with $w=\nu s$, and concavity in the count,
\[
 \E_{P_q}\sum_{i=0}^{Y-1}\frac1{(s+i/\nu)^2}
 \le\frac{(\nu s+1)mq}{s^2(\nu s+mq)}
 \le\frac{2(1+sN)}{s^2}.
\]
Here $q\le2s$ and $\nu m/(\nu+m)\le N$. Replacing $s,q$ by $1-s,1-q$ bounds the failure contribution. At $a=0$ take $\nu\to\infty$. Thus $\E_{P_q}[-\ell''(s)]\le CN/p$ since $Np\ge1$. Taylor expansion of $\E_{P_q}\ell(s)$ at $q$ gives $D_{\rm KL}(P_q\|P_p)\le CN(q-p)^2/p$ as $\E_{P_q}\ell'(q)=0$.

Set $u=c\sqrt{py/N}$ and $q=p+2u$. Choose $c$ small enough that $q\le2p$ and the divergence is at most $y/8$. For $E=\{\widehat p\ge p+u\}$, Proposition~\ref{prop:variance} and Chebyshev give $P_q(E^c)\le q/(Nu^2)\le2/(c^2y)\le1/4$ for large $y_0$. Grouping outcomes according to $E$ gives $P_q(E)\log(1/P_p(E))\le y/8+\log2$, as required.
\end{proof}

\begin{proof}[Proof of Theorem~\ref{thm:local}]
Fix an integer $K\ge\max\{1024,e^{y_0}\}$. Tile $[0,2/K)$ with half-open intervals. For each level $u=4^{-i}$, $i\ge0$, use $M=Kd/\sqrt u$ intervals of length $p_0=u/(K^2d)$. These fit exactly since $\sum_{i\ge0}2^{-i}/K=2/K$. Partition $R=[2/K,1]$ into singletons. Let $\HH_d$ consist of indicators of unions of at most $d$ parts of this partition.

Every $\HH_{d,r}$ shatters $d$ points of $R$. A shattered tuple lies in distinct parts, so it has length at most $d$. Adding two risks bounds the disagreement probability by $r$. For a given sample we may discard unobserved singletons without changing any empirical or population quantities. The remaining choices involve countably many intervals and finitely many observed points, so membership and equality tests give measurability of the traces, $\Delta$, $\omega_S(r)$ and the supremum in~\eqref{eq:local-lower}.

For finitely many disjoint blocks, let $H$ count those receiving at least $q$ observations. Then $\Var H\le\E H$. Given $t$ hits in one block of mass $p$, the rest follow an urn on its complement with mass $\nu(1-p)$ and $m-t$ draws by~\eqref{eq:cell-law}. Using prefixes of the same urn sequence, the conditional probability of at least $q$ hits in a second block is nonincreasing in $t$. Thus the indicators have nonpositive pairwise covariances.

First let $0\le r\le\min\{1,U\}$. Set $L=L_a(r)$, $B=\min\{1,U/L\}$ and $z=NU/d$. Then $B\ge r$ and $\Psi_a(r)\le C(d/m+B)$. Indeed, for $s=\log(U/r)$ we have $L\le1+s\le e^s$, and the square root $\phi(r)$ in~\eqref{eq:relative} satisfies
\[
 \phi(r)^2/U^2=e^{-s}(1+(s-\log z)/z)\le e^{-s}(1+s)\le C/L^2
\]
by continuity at zero. Put $\lambda=128/K^2$ and $k=\lfloor\lambda mB/d\rfloor$. If $k=0$, then $B<d/(\lambda m)$. By Markov's inequality $P_m(R)\ge1/2$ with probability at least $1-4/K$, so the $d$ most frequent points in $R$ give deviation at least $d/(2m)$.

Suppose $k\ge1$. For $j\in\{1,d\}$ set $q=jk\le m/4$. We find disjoint blocks, each a union of at most $j$ parts of total mass at most $\min\{jr/(2d),q/(2m)\}$, such that
\begin{equation}\label{eq:heavy}
 \Var H\le\E H,\qquad \E H\ge0.45\sqrt{Nd}\,e^{-jz/64}.
\end{equation}

If $a\ge1/2$ or $a\ge r/U$, use singleton blocks in $R$. To count them, divide $R$ into equal cells of vanishing diameter. The number of cells with at least $q$ hits converges to $H$ and is bounded by $m$. Summing~\eqref{eq:sparse} and passing to the limit gives
\[
 \Var H\le\E H,\qquad \E H\ge(1-2/K)\tfrac N2 a^{4q}
 \ge(1-2/K)\tfrac N2 e^{-8\lambda jz}.
\]
Here $k\ge1$ rules out $a=r=0$, and we used $\log(1/a)\le2bL$ and $qbL\le\lambda jz$.

Otherwise $b>1/2$ and $L=1+\log(U/r)$. Choose the level $r/4<u\le r$ and group its intervals into blocks of $j$. Each has mass $p=jp_0\le jr/(2d)$. Since $k\ge\lambda mB/(2d)$ and $B\ge r$, we have $mp\le q/64$. Also $Np/(4q)\ge r/(4096U)\ge e^{-9L}$. Summing~\eqref{eq:sparse} over the $M/j$ blocks gives
\[
 \E H\ge\frac{N\sqrt r}{4K}e^{-19qL}
 \ge\frac{\sqrt{Nd}}{4K}e^{-39\lambda jz}.
\]
Indeed $1\le L\le qL/j\le2\lambda z$, so $r\ge(d/N)e^{-2\lambda z}$. Thus~\eqref{eq:heavy} follows from $\log(4K)\le2\lambda z\log(4K)$ and $\lambda(39+2\log(4K))\le1/64$.

If $\tau\le d\log(eN/d)$ take $j=1$. Then $\E H\ge0.43d$ by~\eqref{eq:heavy}, so Paley--Zygmund gives $\Pr(H\ge\E H/20)\ge(19/20)^2\E H/(1+\E H)>1/4$. Otherwise take $j=d$. Then $\E H\ge0.45e^{-\tau/32}$, so $\Pr(H\ge1)\ge\E H/(1+\E H)>\delta$. In either case select $\min\{H,d/j\}\ge d/(50j)$ qualifying blocks. Their union has risk at most $r/2$ and deviation at least $dk/(100m)\ge\lambda B/200$, proving~\eqref{eq:local-lower} since $d/m\le\lambda B$.

For $U<r\le C_0U$ with fixed $C_0$, use nesting and $\Psi_a(r)\le\sqrt{rU}+3U$. For $r>C_0U$ take the level $r/4<u\le r$ and put $y=\log(M/d)\ge\log K\ge y_0$. Since $r>d/N$, $dy+\tau\le C_K NU$. Taking $C_0$ large relative to $K$ gives $Np_0\ge y+\tau/d$.

If $\tau\le dy$, Lemma~\ref{lem:urn-tail} gives at least $\sqrt{Md}$ intervals in expectation with excess mass at least $c\sqrt{p_0y/N}$. By the variance bound and Chebyshev, at least $d$ qualify with probability above $1/4$. Their union gives deviation at least $c'\sqrt{rdy/N}$. If $\tau>dy$, apply the same lemma to a fixed union of $d$ intervals with mass $dp_0$ and tail parameter $\tau$. The deviation is at least $c'\sqrt{r\tau/N}$ with probability at least $e^{-\tau/2}>\delta$. Both unions have risk at most $r/2$. This suffices since $y\asymp\log(e/r)$ and $\phi(r)\ge\phi(U)\ge cU$.
\end{proof}

\section*{AI Disclosure}
\addcontentsline{toc}{section}{AI Disclosure}
GPT 6.3 Astra discovered the proof. The authors take full responsibility for this paper.

\clearpage
\renewcommand{\bibsection}{\section*{\refname}\addcontentsline{toc}{section}{\refname}}
\bibliographystyle{plainnat}
\bibliography{references}

\end{document}